\documentclass[%
 reprint,
 raggedbottom,
 floatfix,
 amsmath,amssymb,
 aps,
 prl,
]{revtex4-2}

\usepackage{graphicx}% Include figure files
\usepackage{dcolumn}% Align table columns on decimal point
\usepackage{multirow}
\usepackage{bm}% bold math
\usepackage[
 colorlinks=true,
 linkcolor=blue,
 citecolor=blue,
 urlcolor=blue,
]{hyperref}% Visible hyperlinks for citations, references, and URLs


\begin{document}
\frenchspacing

\title{Identifying Informative Configurations for Training Machine Learning Potentials}

\author{Songze Huo}
\author{Xiao-Ming Cao}
\email{xmcao@sjtu.edu.cn}
\affiliation{%
State Key Laboratory of Synergistic Chem-Bio Synthesis, School of Chemistry and Chemical Engineering,
Shanghai Jiao Tong University, 800 Dongchuan Road, Shanghai 200240, China
}%

\date{\today}% It is always \today, today,

\begin{abstract}
Identifying informative configurations is central to data-efficient training of machine learning potentials (MLPs).
Model-dependent uncertainty estimates may overlook critical configurations when knowledge of the target system is limited, whereas configurational sparsity does not necessarily imply high training value. Here, we reveal a reversal in the relative effectiveness of configurational density and committee disagreement in identifying large prediction errors as fine-tuning progresses. Exploiting this complementarity, we formulate a joint probabilistic framework that progressively shifts configuration selection from density-guided exploration, enabled by a continuous normalizing flow, to uncertainty-driven model refinement. For Pt$_{13}$, fine-tuning on 256 selected configurations recovers the reference PBE global minimum motif, which is not preserved upon relaxation by potentials trained using committee disagreement or farthest point sampling alone. For liquid water, fine-tuning on only 16 revPBE0-D3 reference configurations reproduces the reference liquid structure and yields a more accurate equilibrium density than either baseline with 32 configurations, without an auxiliary $\Delta$-MLP. Our findings establish a strategy for data-efficient adaptation of pretrained MLPs by accounting for the evolving informativeness of configurations during learning.
\end{abstract}

\maketitle

%\tableofcontents

Machine learning potentials (MLPs) have emerged as foundation tools for atomistic simulations. Besides model expressivity \cite{Behler2007NNP, Bartok2010GAP, Shapeev2016MTP, Batatia2022MACE}, their predictive accuracy relies significantly on the training data from first-principles calculations, particularly their configurational coverage on the target system. The recent emergence of pretrained universal MLPs offers a promising starting point for simulations of new systems, yet their adaptation still requires informative reference data. Conventional molecular dynamics (MD) sampling often revisits similar configurations, yielding redundant datasets and squandering unnecessary costs on computationally expensive first-principles labeling. Active learning is thus essential for identifying informative configurations for first-principles labeling, enabling reliable MLPs to be constructed within a limited computational budget {\cite{Smith2018Active,Schran2021Aqueous,Kulichenko2024DataGeneration}}. \par

Existing active learning strategies mainly rely on two types of information. One probes the limits of model reliability using criteria such as D-optimality~\cite{Podryabinkin2017Active}, model disagreement in concurrent learning~\cite{Zhang2020DPGEN}, and Bayesian predictive uncertainty~\cite{Vandermause2020FLARE}, with committee models and evidential learning providing practical uncertainty estimates~\cite{Schran2020Committee,Xu2026Evidential}. The other prioritizes data diversity or novelty, as exemplified by DIRECT sampling~\cite{Qi2024DIRECT} and random network distillation (RND)~\cite{Finkbeiner2024Minimal}. Although combining configurations independently selected by both strategies seems advantageous, neither criterion alone reliably identifies informative configurations. Uncertainty estimates are inherently model-dependent. Committee members sharing a pretrained prior may agree even where the potential energy surface (PES) is inaccurate, systematically overlooking informative configurations. Conversely, diversity-based criteria disregard the model’s predictive capabilities, leaving the informativeness of sparsely distributed configurations uncertain. Hence, simple data aggregation may fail to efficiently identify configurations critical to model improvement.

\begin{figure}[t]
\centering
\includegraphics[width=\columnwidth]{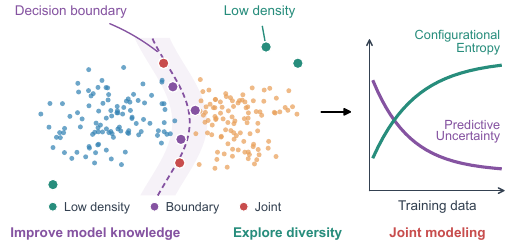}
\caption{\label{fig:toc}Probabilistic characterization of predictive uncertainty and configurational coverage. Green, purple, and red points denote candidates in low-density regions, near the schematic decision boundary, and satisfying both criteria, respectively. Boundary sampling refines model predictions, while CNF-guided sampling explores sparsely represented configurations. The curves (right) illustrate the complementary objectives of reducing predictive uncertainty and increasing configurational entropy, defined as the differential entropy of the CNF-learned distribution.}
\end{figure}

We therefore formulate a joint probabilistic framework that integrates MLP predictive uncertainty with explicit configurational density estimates from a continuous normalizing flow (CNF). As illustrated in Fig.~\ref{fig:toc}, our strategy simultaneously promotes configurational exploration and reduces predictive uncertainty by targeting sparsely represented configurations with high predictive uncertainty. The CNF identifies candidates in low-density regions independently of the MLP, while committee disagreement ranks them by predictive uncertainty, prioritizing critical configurations for labeling and model refinement.

\begin{figure*}[!tp]
\centering
\includegraphics[width=\textwidth]{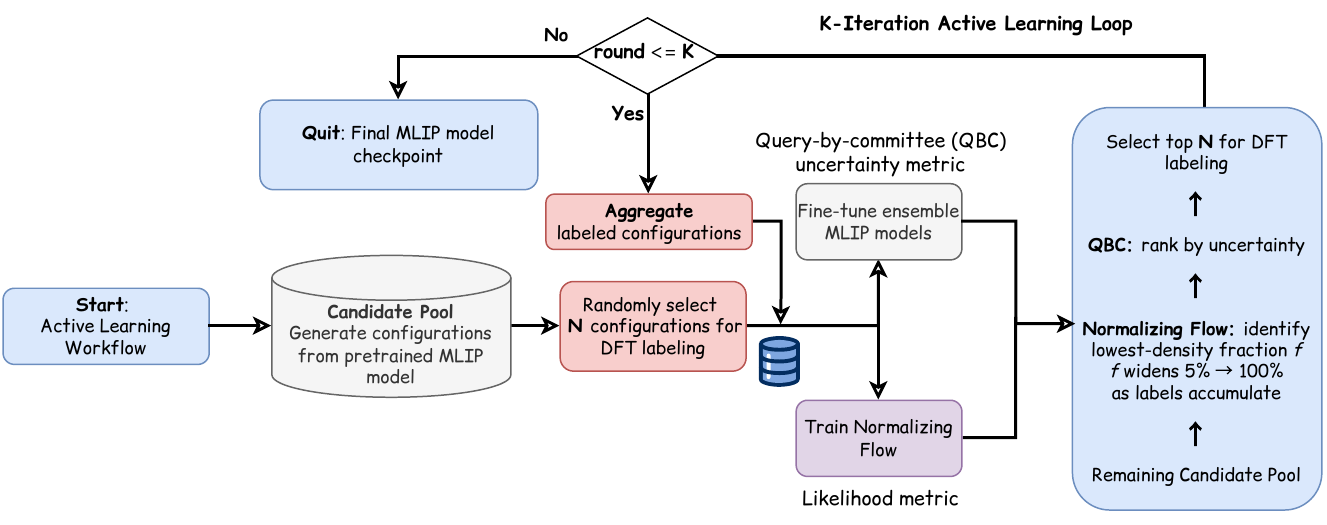}
\caption{\label{fig:workflow} pCNF-QBC active learning workflow integrating predictive uncertainty and configurational coverage. A pretrained MLP generates a candidate pool through atomistic simulations, from which $N$ configurations are randomly selected for initial DFT labeling. At each iteration, fine tuning the
MLP committee on accumulated DFT data updates the prior knowledge, and
committee disagreement provides an estimate of posterior
predictive uncertainty. The CNF retains the lowest-density fraction ($f$) of the remaining pool, and committee disagreement ranks the retained candidates to select the top $N$ for DFT labeling. As labels accumulate, $f$ increases from 5\% to 100\%. The newly labeled
configurations are added to the training set for the next iteration.
The cycle stops after $K$ iterations or when the labeled dataset reaches its prescribed size limit.
In this work, $N=1$, so one configuration is labeled at each step.}
\end{figure*}

The joint probabilistic framework is built upon Bayes’ theorem, iteratively updating the posterior distribution over the MLP parameters, $\theta$, towards the target system,
\begin{equation}
 p(\theta\mid\mathcal D)
 =\frac{p(\mathbf y\mid\mathbf X,\theta)
 \,p(\theta)}
 {p(\mathbf y\mid\mathbf X)},
 \label{eq:bayes-posterior}
\end{equation}
where $\mathcal D=\{(X_i,y_i)\}$ is the previously acquired data, with $\mathbf X=\{X_i\}$ and $\mathbf y=\{y_i\}$ denoting the atomic configurations and their reference energies and forces, respectively. $p(\mathbf y\mid\mathbf X,\theta)$ is the likelihood of the reference data for given $\mathbf X$ and $\theta$, and $p(\theta)$ is the parameter prior. For a candidate configuration $X_j$, $p(y_j\mid X_j,\theta)$ is the predictive distribution of its energy and forces $y_j$ at fixed $\theta$. Therefore, averaging over $\theta$ with weights of $p(\theta\mid\mathcal D)$ gets the posterior predictive distribution,
\begin{equation}
 p(y_j\mid X_j,\mathcal D)
 =\int p(y_j\mid X_j,\theta)\,p(\theta\mid\mathcal D)\,\mathrm d\theta.
 \label{eq:posterior-predictive}
\end{equation}
This distribution corresponds to the predictive uncertainty of MLP, which could be estimated by the disagreement among independently trained models \cite{Lakshminarayanan2017Ensembles,Schran2020Committee}.

Thus, Bayes’ theorem provides the posterior predictive distribution, which we combine with the configurational marginal to form the joint distribution,
\begin{equation}
 p(X_j,y_j\mid\mathcal D)
 =p(y_j\mid X_j,\mathcal D)\,p(X_j\mid\mathcal D),
 \label{eq:joint-factorization}
\end{equation}
where $p(X_j\mid\mathcal D)$ denotes the configurational density at candidate $X_j$ given $\mathcal D$, estimated by a density model $q_\phi(X_j)$ with parameters $\phi$ learned from the configurations in $\mathcal D$. Replacing $p(X_j\mid\mathcal D)$ with $q_\phi(X_j)$ gives our joint model $\widetilde p$ with log density,
\begin{equation}
 \log\widetilde p(X_j,y_j\mid\mathcal D)
 =\log p(y_j\mid X_j,\mathcal D)+\log q_\phi(X_j).
 \label{eq:joint-log}
\end{equation}

The density $q_\phi$ can be learned by a CNF model~\cite{Chen2018NODE,Grathwohl2019FFJORD}. The candidate's
log density is given by the continuous change-of-variables formula, 
\begin{equation}
 \log q_\phi(\bm x)=\log p_0(\bm x_0)
 -\int_0^1\operatorname{div}\bm v_\phi(\bm x_t,t)\,\mathrm dt,
 \label{eq:cnf-main}
\end{equation}
where $\bm x$ denotes the atomic coordinates of a candidate configuration $X_j$, $\bm x_t$ is the state at flow time $t$ in the trajectory that is generated by the learned velocity field $\bm v_\phi$ and reaches $\bm x$ at $t=1$, and a simple base density $p_0$ is evaluated at its starting point $\bm x_0$, obtained by integrating backward from $\bm x$. The velocity field $\bm v_\phi$, parameterized by an equivariant PaiNN network~\cite{Schutt2021PaiNN}, is learned by conditional flow matching~\cite{Lipman2023FlowMatching,Tong2024CFM}. The higher the negative log likelihood (NLL, $-\log q_\phi(\bm x)$), the more sparsely the region around $\bm x$ is represented in $\mathcal D$. The CNF training and evaluation details are given in the Supplemental Material (SM)~\cite{SupplementalMaterial}.\par

Building on this joint probabilistic framework, we develop an iterative active learning workflow termed progressive continuous normalizing flow-query by committee (pCNF-QBC) (Fig.~\ref{fig:workflow}). The pretrained MLP encodes prior knowledge of the PES, which is updated by fine-tuning the committee on accumulated DFT data. Committee disagreement then provides an empirical estimate of posterior predictive uncertainty. Jointly exploiting both terms in Eq.~(\ref{eq:joint-log}) targets configurations that improve both configurational coverage and predictive accuracy. Their relative importance may evolve during learning. With few labeled configurations, committee disagreement may be limited by the pretrained prior and poorly reflect prediction errors on the target system. In contrast, CNF density estimates, independent of MLP predictions, guide exploration toward regions underrepresented in $\mathcal{D}$. As configurational coverage improves, committee disagreement becomes increasingly informative. Accordingly, at each iteration, a density gate retains the lowest-density fraction of the remaining pool, only within which QBC~\cite{Schran2020Committee} ranks candidates for DFT labeling. As labels accumulate, the gate progressively expands to encompass the entire pool, shifting the selection emphasis from configurational exploration to predictive uncertainty reduction. Newly labeled configurations update both the committee and CNF for subsequent iterations.

\begin{figure*}[!tp]
\centering
\includegraphics[width=0.90\textwidth]{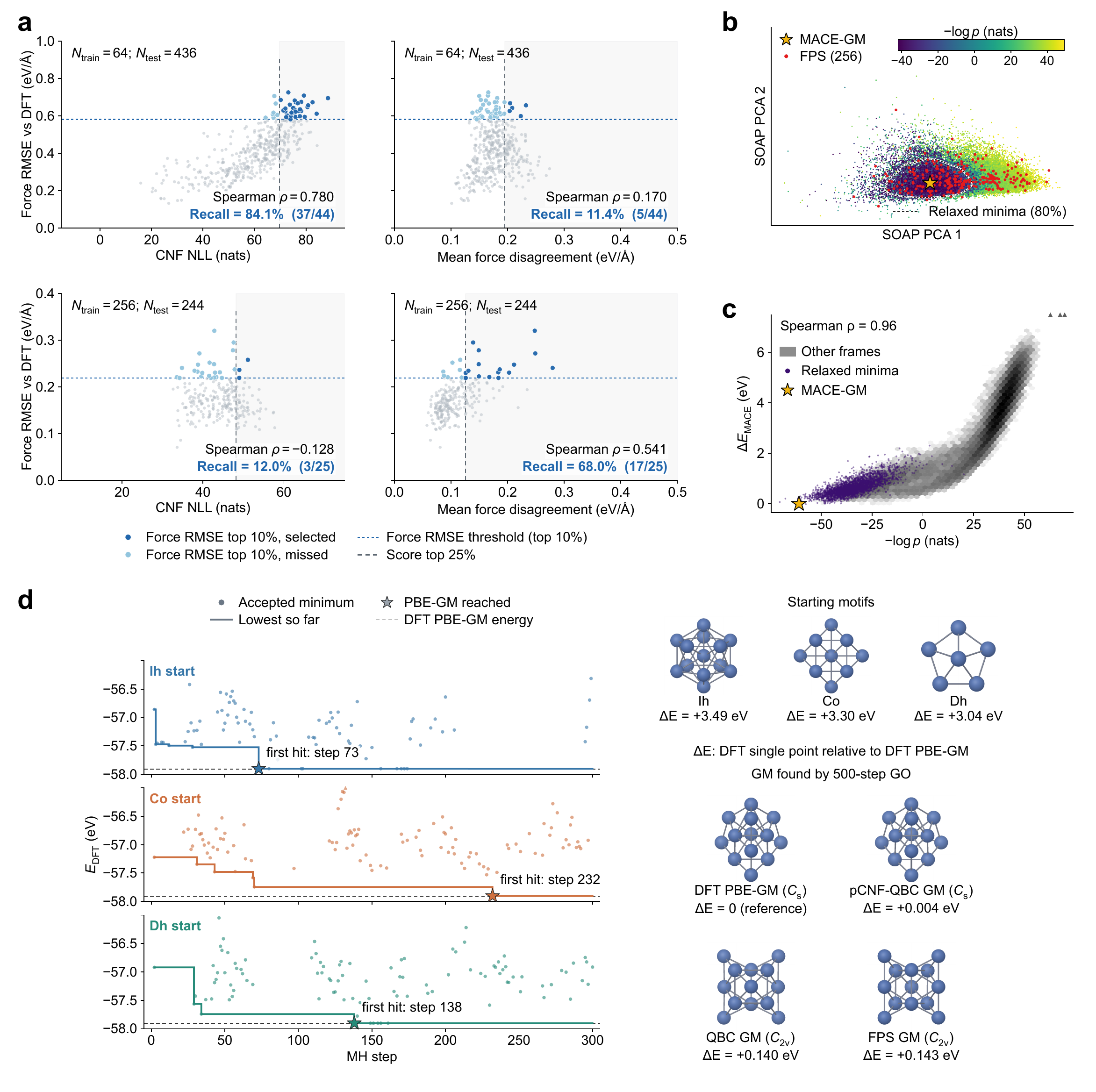}
\caption{\label{fig:embedding}Sampling diagnostics and recovery of the Pt$_{13}$ PBE-GM. (a) Mean force RMSE against DFT for the four committee members versus CNF NLL (left) and mean force disagreement (right) with 64 (top) and 256 (bottom) training configurations. Shading indicates the top-scoring 25\% of test configurations, while dark and light blue points denote the configurations with the highest-force-error 10\% captured and missed, respectively. $\rho$ denotes the Spearman correlation with force RMSE, and recall quantifies the fraction of high-force-error configurations captured. (b) SOAP-PCA projection of the candidate pool colored by CNF NLL ($-\log p$), with the 80\% contour of relaxed minima (dashed), MACE-GM (star), and 256 FPS-selected configurations (red dots). (c) Pretrained MACE energies relative to MACE-GM versus CNF NLL. (d) Left: first 300 of 500 MH steps using the pCNF-QBC potential, showing PBE single point energies of accepted minima (dots), lowest energy found so far (solid lines), first recovery of the PBE-GM motif (stars), and PBE-GM energy (dashed lines). Right: initial motifs, PBE-GM, and GMs identified by the three fine-tuned potentials in 500-step searches, with PBE single point energies $\Delta E$ relative to PBE-GM.}
\end{figure*}

% Keep the Pt13 heading with its opening lines across a column or page break.
\begingroup
\clubpenalties 4 10000 10000 10000 0
\textit{Pt$_{13}$ global optimization---}
We first applied pCNF-QBC to Pt$_{13}$ global optimization (GO) using minima hopping (MH)~\cite{Goedecker2004MinimaHopping}, starting from
icosahedral (Ih), cuboctahedral (Co), and decahedral (Dh) structures. The pretrained MACE-OMAT-small potential~\cite{Batatia2022MACE,MACEOMATRelease} predicts an incorrect global minimum (MACE-GM) and fails to preserve the PBE global minimum (PBE-GM) upon relaxation. Still, configurations sampled during these searches constituted the candidate pool. A CNF fitted to this pool assigns the highest density to the MACE-GM basin, as revealed by the SOAP projection~\cite{Bartok2013SOAP} (Fig.~\ref{fig:embedding}b). Notably, the CNF NLL correlates strongly with the pretrained MLP energy, despite the CNF being trained solely on atomic coordinates (Fig.~\ref{fig:embedding}c). Density screening thus offers a route to counteract the sampling bias inherited from the pretrained MLP.\par
\endgroup

%pCNF-QBC screens for low CNF density before ranking candidates by committee disagreement.
We benchmarked pCNF-QBC against conventional QBC, which relies solely on committee disagreement, and farthest point sampling (FPS), which maximizes the minimum distance to previously selected configurations in the MACE-OMAT-small feature space. Each method selected 256 configurations from the same pool for spin-polarized PBE labeling~\cite{Perdew1996PBE} and the same pretrained potential fine-tuning under identical training conditions (see SM~\cite{SupplementalMaterial}). Using each fine-tuned potential, we performed 500-step MH searches from the three initial motifs and evaluated all resulting minima by DFT single point calculations (Fig.~\ref{fig:embedding}d). pCNF-QBC consistently recovers the $C_s$-symmetric PBE-GM from all three motifs, whereas QBC and FPS converge to a $C_{2v}$ structure lying 0.14~eV higher in energy. To elucidate this discrepancy, we relaxed the PBE-GM using each potential under identical conditions. pCNF-QBC preserves the target topology, whereas QBC and FPS distort it (Fig.~S2 in the SM~\cite{SupplementalMaterial}). The failure of QBC and FPS stems from an inaccurate reconstruction of the PBE PES, rendering PBE-GM not to be a local minimum of either potential.

Importantly, the ability of configurational density and committee disagreement to identify PES prediction errors reverses during pCNF-QBC learning (Fig.~\ref{fig:embedding}a). With 64 training configurations selected by pCNF-QBC, the largest errors occur in sparsely represented configurations. The highest-NLL quartile captures 84.1\% of the test configurations with the largest force errors (top 10\%, 44 of 436 configurations), far exceeding the random baseline (25\%), whereas the highest-disagreement quartile captures only 11.4\%. This limited predictive power of committee disagreement, likely inherited from the pretrained prior, is consistent with the failure of QBC to recover the PBE-GM.  As configurational coverage improves and fine-tuning on accumulated DFT data refines the committee's knowledge of the target system, the trend reverses. As labeled configurations increase to 256, the corresponding recalls are 12.0\% and 68.0\%  for the highest-error subset (25 of 244 remaining test configurations), respectively. The committee disagreement captures most of the remaining errors. This reversal supports our progressive density-gate schedule, which retains 5\% of the candidate pool through 64 labeled configurations and expands to 100\% by 256, thereby shifting selection from density-guided exploration to uncertainty-driven exploitation. 

\begin{table}[!tb]
\caption{Information measures for Pt$_{13}$ subsets in bits per
configuration. $h_{\mathrm{model}}$ was estimated from 1024 model samples.}
\label{tab:pt13-entropy}
\setlength{\tabcolsep}{3pt}
\renewcommand{\arraystretch}{1.12}
\begin{ruledtabular}
\begin{tabular*}{\columnwidth}{@{\extracolsep{\fill}}lrr@{\hspace{10pt}}rr@{}}
 & \multicolumn{2}{c}{$N_{\mathrm{sel}}=32$} & \multicolumn{2}{c}{$N_{\mathrm{sel}}=128$}\\
Method & $h_{\mathrm{data}}$ & $h_{\mathrm{model}}$
 & $h_{\mathrm{data}}$ & $h_{\mathrm{model}}$\\
\colrule
CNF & \textbf{83.35} & \textbf{91.76} & \textbf{88.25} & \textbf{85.91}\\
FPS-MACE & 68.27 & 83.56 & 71.33 & 82.35\\
FPS-SOAP & 63.10 & 82.23 & 69.57 & 80.74\\
DIRECT & 63.43 & 83.76 & 64.92 & 80.05\\
RND & 62.73 & 77.01 & 65.20 & 79.01\\
Random & 50.35 & 75.79 & 59.96 & 73.97\\
\end{tabular*}
\end{ruledtabular}
\end{table}

These results underscore the importance of broad configurational coverage at the early stages of active learning. Interestingly, although FPS is designed to promote configurational diversity, many FPS-MACE-selected configurations remain concentrated in the high-density MACE-GM basin (Fig.~\ref{fig:embedding}b). To complement the GO benchmarks, we used CNFs to quantify configurational information across a broader range of selection strategies prioritizing data diversity. From the same
Pt$_{13}$ candidate pool generated by MACE-OMAT-small, we selected
$N_{\mathrm{sel}}=32$ or $128$ configurations using CNF density selection,
FPS-MACE, FPS-SOAP~\cite{Bartok2013SOAP},
DIRECT~\cite{Qi2024DIRECT},
RND~\cite{Burda2019RND,Finkbeiner2024Minimal}, and random sampling.
A separate evaluation CNF is fitted to each subset for 50 epochs under identical settings. For the learned density $q$, the mean self-information of the selected configurations is
\begin{equation}
 h_{\mathrm{data}}=-\frac{1}{N_{\mathrm{sel}}}\sum_{i=1}^{N_{\mathrm{sel}}}\log_2 q(\bm x_i),
\end{equation}
and the configurational entropy of the distribution is
\begin{equation}
 h_{\mathrm{model}}=-\mathbb E_{\bm x\sim q}[\log_2 q(\bm x)].
 \label{eq:entropy-evaluation}
\end{equation}
Both quantities, expressed in bits per configuration, characterize the average negative log density of the selected configurations and the dispersion of the learned distribution, respectively. At both subset sizes, CNF density selection yields the highest $h_{\mathrm{data}}$ and $h_{\mathrm{model}}$ (Table~\ref{tab:pt13-entropy}), consistent with broader configurational coverage.

\textit{Liquid water at the hybrid GGA level---}
We next investigated whether pCNF-QBC enables direct transfer of a pretrained GGA-level MLP to hybrid functional accuracy with minimal reference data, without introducing an auxiliary $\Delta$-MLP. We adopted revPBE0-D3, which accurately describes liquid water~\cite{Cheng2019Water} but incurs a computational cost at least an order of magnitude higher than PBE~\cite{Mandal2020Hybrid}. This cost motivates fine-tuning the pretrained PBE-level MLP with as few hybrid functional reference configurations as possible.

We compared FPS, QBC, and pCNF-QBC using 8, 16, or 32 training configurations selected from a common pool generated by MD simulations of 128 water molecules at 300 K with pretrained MACE-OMAT-small. The selected configurations were labeled at the revPBE0-D3 level with zero damping~\cite{Grimme2010D3} and used to fine-tune the pretrained potential (see SM~\cite{SupplementalMaterial}). NPT simulations at 1 bar probe the equilibrium density and oxygen--oxygen radial distribution function (RDF), $g_{\mathrm{O-O}}(r)$, while NVT simulations at $1~\mathrm{g{\cdot}cm}^{-3}$ assess the liquid structure at fixed density. Each model was evaluated using four independent 30 ps production trajectories per ensemble. 

\begin{figure}[!tbp]
\centering
\includegraphics[width=\columnwidth]{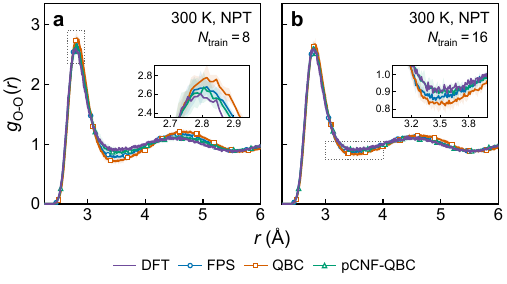}
\caption{\label{fig:water-rdf}O-O RDFs of liquid water from
NPT simulations at 300~K and 1~bar. MACE-OMAT-small was fine-tuned on
(a) 8 or (b) 16 configurations selected by FPS, QBC, or pCNF-QBC. MLP
curves are means of four independent MD runs of each fine-tuned model. Shading gives pointwise 95\% Student-$t$
confidence intervals. Purple curves show revPBE0-D3 DFT results. The
insets enlarge the dotted boxes around the first peak in (a) and the
first minimum in (b).}
\end{figure}

In NPT simulations, pCNF-QBC with only eight training configurations most closely reproduces the revPBE0-D3 reference RDF across the first two coordination shells, whereas QBC overestimates the first peak and, like FPS, underestimates the first minimum (Fig.~\ref{fig:water-rdf}a). With 16 configurations, pCNF-QBC accurately captures the first minimum, which remains underestimated by both QBC and FPS (Fig.~\ref{fig:water-rdf}b). At fixed density, pCNF-QBC also yields RDFs in close agreement with both DFT and experiment~\cite{Skinner2013Water} (Fig.~S3 in the SM~\cite{SupplementalMaterial}).

\begingroup
\clubpenalties 2 10000 0\relax
The NPT equilibrium densities provide a more discriminating benchmark of the
selection methods (Table~\ref{tab:water-density}). Across all training set sizes, the pCNF-QBC potential yields the closest agreement with the revPBE0-D3 reference density. Remarkably, even with 32 training configurations, FPS and QBC exhibit larger deviations than pCNF-QBC trained on only 16. These results demonstrate that pCNF-QBC enables data-efficient transfer of pretrained GGA-level potentials to reproduce hybrid functional structural and thermodynamic properties.
\par
\endgroup

\begin{table}[!t]
\caption{Equilibrium densities of liquid water at 300 K and 1 bar (in $\mathrm{g}{\cdot}\mathrm{cm}^{-3}$). MACE-OMAT-small was fine-tuned on 8, 16, or 32 configurations selected by each method and labeled at the revPBE0-D3 level. Values are means $\pm$ sample standard deviations of the time-averaged densities from four independent NPT trajectories. }
\label{tab:water-density}
\footnotesize
\setlength{\tabcolsep}{2.5pt}
\renewcommand{\arraystretch}{1.12}
\begin{ruledtabular}
\begin{tabular}{@{}lccc@{}}
 & \multicolumn{3}{c}{Number of training configurations}\\
Method & 8 & 16 & 32\\
\hline
FPS & $0.943\pm0.009$ & $0.985\pm0.003$ & $0.988\pm0.003$\\
QBC & $0.900\pm0.006$ & $0.956\pm0.005$ & $0.987\pm0.003$\\
pCNF-QBC & $0.968\pm0.009$ & $\bm{1.002\pm0.005}$ & $\bm{1.004\pm0.008}$\\
\hline
\multicolumn{2}{@{}l}{Reference}
 & \multicolumn{2}{c@{}}{$\rho$ ($\mathrm{g}{\cdot}\mathrm{cm}^{-3}$)}\\
\multicolumn{2}{@{}l}{DFT (revPBE0-D3)}
 & \multicolumn{2}{c@{}}{1.026}\\
\multicolumn{2}{@{}l}{NIST/IAPWS-95}
 & \multicolumn{2}{c@{}}{0.997~\cite{NISTWebBook,Wagner2002IAPWS}}\\
\end{tabular}
\end{ruledtabular}
\end{table}

\textit{Discussion---}
Our results reveal a stage-dependent complementarity between configurational novelty and predictive uncertainty in active learning of pretrained MLPs. Early in fine-tuning, committee disagreement may poorly reflect target-specific errors owing to the shared pretrained prior, whereas CNF density estimates identify underrepresented configurations without relying on MLP predictions. As configurational coverage improves and the committee adapts to the target system, disagreement becomes more informative than density. By exploiting this reversal, we propose a joint probabilistic framework of pCNF-QBC that progressively shifts selection from configurational exploration to uncertainty-driven model refinement. Our framework offers a route to reducing first-principles labeling costs when adapting pretrained MLPs to new systems or even higher levels of electronic structure theory.

\vspace{0.5\baselineskip}
\textit{Acknowledgments---}
This work is supported by National Key R\&D Project of China (2023YFA1507601) and National Natural Science Foundation of China (22673068). We acknowledge Open Source Supercomputing Center of S-A-I for the computing resources.

\vspace{0.5\baselineskip}
\textit{Data availability---}
The code implementation and all data associated with this work will be made publicly available upon publication.
% TODO: After publication, replace the sentence above with the two below and restore the CodeRepository and DataRepository bibitems.
% The code implementation is publicly available at~\cite{CodeRepository}.
% All data associated with this work are available at~\cite{DataRepository}.

%

\end{document}